\documentclass[sigconf,nonacm]{acmart}

\setcopyright{none}
\acmConference[WSDM '27]{Twentieth ACM International Conference on Web Search and Data Mining}{February 15--19, 2027}{Hong Kong, China}
\acmYear{2027}

\usepackage{multirow}
\usepackage{enumitem}
\usepackage{balance}
\newcommand{\pafc}{PA-FC}
\newcommand{\mf}{Macro-F1}

\title{Relevance Is Not Admissibility: When Does Source Conditioning Help Web Fact Verification?}

\author{Gaurav Kumar}
\orcid{0009-0001-2988-1361}
\affiliation{%
  \department{Department of Data Science and Engineering}
  \institution{Indian Institute of Science Education and Research Bhopal}
  \city{Bhopal}
  \state{Madhya Pradesh}
  \country{India}}
\email{gaurav22@iiserb.ac.in}

\author{Akshay Agarwal}
\orcid{0000-0001-7362-4752}
\affiliation{%
  \department{Department of Data Science and Engineering}
  \institution{Indian Institute of Science Education and Research Bhopal}
  \city{Bhopal}
  \state{Madhya Pradesh}
  \country{India}}
\email{akagarwal@iiserb.ac.in}

\author{Jasabanta Patro}
\orcid{0000-0003-2461-9679}
\affiliation{%
  \department{School of Engineering \& Technology}
  \institution{Rajiv Gandhi National Aviation University}
  \city{Fursatganj}
  \state{Uttar Pradesh}
  \country{India}}
\email{j.patro@rgnau.ac.in}

\begin{document}

\begin{abstract}
Web retrieval ranks evidence by relevance, whereas fact verification must decide whether retrieved evidence is \emph{adequate} for adjudicating a claim. We study this post-retrieval gap with \textit{Provenance-Aware Fact Checking} (\pafc{}), a fixed-evidence framework that preserves the retrieved set and order while describing each item along four dependent axes: claim--evidence relation (F1), source family and leakage sensitivity (F2), a source-level trust prior derived from F2 (F3), and item-level provenance and evidential-role cues combining F2/F3 with visible item properties (F4). These signals are serialized into one compact line per item and jointly consumed with the original evidence; removing this line yields the matched evidence-only control. We evaluate \pafc{} on AVeriTeC, PubHealth, RAGuard, and LIAR-RAW using Qwen2.5-7B-Instruct and Llama-3.1-8B-Instruct. Across these different evidence settings, \pafc{} improves over the corresponding reference pipelines. Strictly matched comparisons reveal why baseline and pipeline differences must be separated from the effect of source conditioning. The improvements are concentrated in decisions involving mixed, insufficient, or partial support. Information-group ablations and relation-controlled comparisons show that structured source, provenance, and evidential-role information adds value beyond the claim--evidence relation alone. In the relation-controlled comparison, the full description is strongest across all four datasets. We further examine source conditioning with respect to source resolution, source diversity, and fact-check exposure.
\end{abstract}


\maketitle
\begingroup
\renewcommand{\thefootnote}{}
\footnotetext[0]{This is the authors' accepted manuscript, accepted for publication in the Findings of WSDM 2027 (February 15--19, 2027, Hong Kong, China). DOI: \url{https://doi.org/10.1145/3862322.3863716} (forthcoming).}
\endgroup
\renewcommand{\shortauthors}{Gaurav Kumar, Akshay Agarwal, \& Jasabanta Patro}

\begin{figure}[!ht]
\centering
\includegraphics[width=.93\columnwidth]{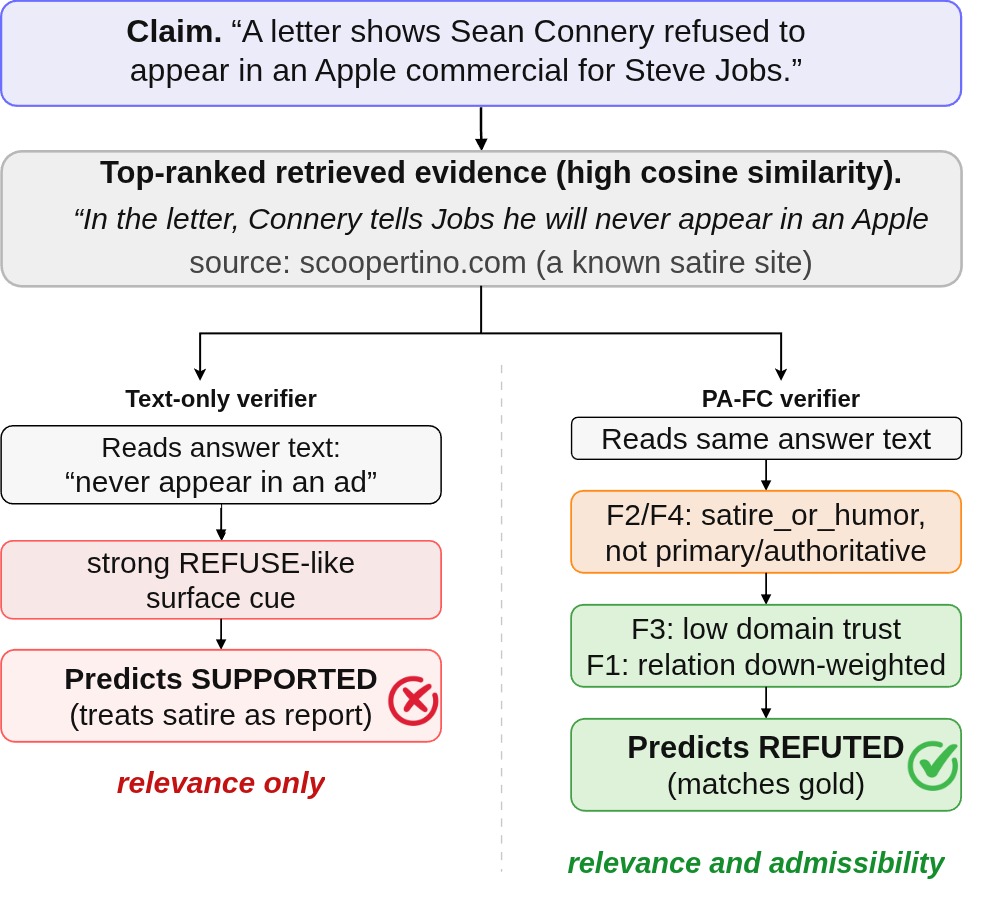}
\caption{Relevance is not admissibility. Two pieces of evidence can be
equally relevant to a claim yet play different evidential roles. PA-FC makes
these roles visible to the verifier while leaving the retrieved evidence
unchanged.}
\Description{Flow diagram. A claim that a letter shows Sean Connery refused an Apple commercial retrieves a highly relevant item from a satire site. A text-only verifier reads only the text and wrongly predicts Supported. The PA-FC verifier sees satire, low-trust and not-primary cues and correctly predicts Refuted.}
\label{fig:teaser}
\end{figure}

\section{Introduction}
\label{sec:introduction}

Web fact verification usually follows two steps: retrieve evidence that is relevant to a claim, and then use that evidence to decide the claim's verdict. These two steps are related, but they are not the same. A page can be highly relevant and still be poor evidence: it may repeat the claim without proving it, report what someone alleged without checking it, copy another article, present satire as ordinary text, or be a fact-check page that directly reveals an already-adjudicated verdict. At the same time, an official record or primary document may share few words with the claim yet provide the evidence that actually settles it. We call this difference the gap between \emph{relevance} and \emph{admissibility}. Here, admissibility is used in a practical rather than legal sense: whether a retrieved item is
not only related to the claim, but also suitable evidence for deciding its verdict. This distinction is especially important on the open Web, where
evidence comes from sources with very different roles and levels of
authority \cite{guo2022survey,schlichtkrull2023averitec,
chen2024complex,venktesh2025factir,zeng2025raguard}.

The distinction can be understood through two simple questions. Retrieval
asks \emph{``Is this page related to the claim?''} Verification must also
ask \emph{``What does this page actually establish, where does it come
from, and what role should it play in the decision?''} Two items may be
equally relevant in wording while differing greatly in how useful they are
as evidence. Figure~\ref{fig:teaser} illustrates this gap: surface agreement
can point to the wrong verdict when an item plays the wrong evidential role.
In this example, both branches read the \emph{same} retrieved satire
item: it is highly relevant to the claim but cannot serve as support, so the
text-only verifier treats it as a factual report, whereas \pafc{} exposes its
satirical role.

Using source information for fact verification is not new. Prior work has
used claim--evidence stance, source reliability, source embeddings, leakage
detection, evidence filtering, credibility-aware ranking, and trust-aware
retrieval or reasoning
\cite{karadzhov2017external,popat2017truth,popat2018declare,
chrysidis2024credule,hwang2025rarag,ijcai2025p1073,liu2026claimclaire}.
Recent LLM-based fact-checking systems have also combined evidence retrieval
with structured or adaptive reasoning
\cite{zhang2026knowfc,wu2026dagfc}. Related work has also explored entailment-based evidence classification and consolidation for veracity prediction~\cite{kumar-etal-2026-entailed}.
These systems often change retrieval, filtering, aggregation, or reasoning alongside evidence descriptions, making their individual effects difficult
to isolate. This leaves a basic question open:
\emph{if the retrieved evidence is kept exactly the same, does explicitly
describing its relation, source, trust, and evidential role help the verifier
make a better decision?}
The answer is not obvious: adding more evidence information does not
always help, since some partial descriptions lower \mf{}
(Sec.~\ref{sec:ablation}) and deleting leakage-flagged evidence can outperform
describing it (Sec.~\ref{sec:bounds}).

We study this question with \textit{Provenance-Aware Fact Checking} (\pafc{}), a post-retrieval evidence-conditioning framework. \pafc{} does
not retrieve new documents, rerank the evidence, or remove items from the primary evidence set.
Instead, it adds a short, readable description to each
retrieved item that states whether the item supports, refutes, or is neutral to the claim. It also identifies its source family and possible leakage and provides a coarse source-level trust prior. Furthermore, it summarizes the provenance, evidential role, and visible risks of the evidence. The source-level trust information is derived from the source description, while the item-level summary combines this source context with page-specific cues. These descriptions are deliberately dependent rather than independent votes.
The verifier must combine \emph{what an item says} with \emph{what role that item can reasonably
play} when deciding the final verdict.
We evaluate \pafc{} on four different evidence settings: AVeriTeC,
PubHealth, RAGuard, and LIAR-RAW using Qwen2.5-7B-Instruct and
Llama-3.1-8B-Instruct. The main finding is that source conditioning helps, but \emph{not uniformly}. Under strictly matched comparisons, \pafc{} improves Macro-F1 by $+0.04$ on PubHealth and $+0.11$ on LIAR-RAW, with both confidence intervals excluding zero. AVeriTeC shows a smaller positive effect whose interval includes zero. RAGuard provides an important diagnostic case: relative to its reproduced pipeline, PA-FC appears to improve from $0.46$ to $0.67$ Macro-F1, but this large difference disappears under the matched evidence-only comparison. This shows why source-aware methods must be evaluated against controls that separate conditioning from baseline and pipeline differences.

We assert that the gains concentrate on mixed, insufficient, or partially supported decisions. Ablations reveal non-additive F1--F4 interactions, and the full description is strongest in relation-controlled comparisons across all four datasets. The effect depends on evidence conditions: AVeriTeC benefits mainly when
fact-check pages are exposed and sources resolved, while RAGuard offers little source diversity. Filtering risky evidence can also outperform conditioning. Thus the key question is \emph{when} source information helps. For Web search, relevance alone cannot guarantee sufficient, independent, or leakage-safe evidence; retrieval quality and verifier-side conditioning must therefore be evaluated separately.

\noindent\textbf{Our main contributions are:}
\begin{itemize}[leftmargin=*]

    \item \textbf{A controlled fixed-evidence protocol.}
    We isolate the verifier-side value of evidence description by keeping the
    claim, retrieved evidence, order, verifier, training budget, and evaluation
    setup fixed, separating source conditioning from changes caused by
    retrieval, reranking, or filtering.

    \item \textbf{A compact and auditable provenance-aware framework.}
    We introduce \pafc{}, which jointly exposes claim--evidence relation,
    source family and leakage information, source-level trust, and item-level
    evidential role through the dependent F1--F4 description, without changing
    retrieval or requiring a new verifier architecture.

    \item \textbf{An empirical account of when source conditioning helps.}
    Across four datasets and two verifier families, matched experiments show
    reliable gains on PubHealth and LIAR-RAW, concentrated on evidence-sensitive
    decisions. Ablations, relation-controlled source comparisons, error analysis,
    and boundary analyses further identify source resolution, source diversity,
    and fact-check exposure as important conditions governing when source
    conditioning is useful.
\end{itemize}

\begin{table*}[t]
\caption{Closest source-aware verification paradigms and their differences
from PA-FC. Our contribution is the fixed-evidence verifier-side
intervention and the study of when source conditioning helps, rather than
the introduction of stance or credibility signals themselves.}
\label{tab:rw}
\centering
\scriptsize
\begin{tabular}{p{2.15cm}p{2.75cm}p{2.65cm}cp{6.15cm}}
\toprule
Work & Signal & Intervention & Evidence changed? & Difference from PA-FC\\
\midrule

Karadzhov et al.~\cite{karadzhov2017external}
& unreliable-domain list
& retrieval exclusion
& Yes
& removes sources rather than describing the same evidence to the verifier\\

Popat et al.~\cite{popat2017truth}
& stance + source reliability
& joint credibility model
& Yes
& jointly models credibility rather than isolating verifier-side conditioning\\

DeClarE~\cite{popat2018declare}
& source representations
& dedicated verifier
& No
& source information is learned inside a specific verification architecture\\

CREDULE~\cite{chrysidis2024credule}
& credible/unreliable/leaked evidence
& evidence filtering
& Yes
& detects and removes risky evidence rather than retaining it with visible cues\\

RA-RAG~\cite{hwang2025rarag}
& estimated source reliability
& retrieval + aggregation
& Yes
& reliability changes evidence retrieval and voting\\

HeterMV~\cite{gu2026hetermv}
& source-aware evidence graph
& graph reasoning
& Yes
& restructures the evidence before verification\\

CONFACT~\cite{ijcai2025p1073}
& source background
& filtering/ranking/generation
& Often
& studies source-aware RAG under conflicting evidence rather than a fixed-evidence control\\

ClaimCLAIRE~\cite{liu2026claimclaire}
& reliability tiers
& agentic retrieval/synthesis
& Yes
& changes retrieval, evidence selection, and reasoning jointly\\

PA-FC (ours)
& relation + source + trust + item role
& verifier input only
& No
& measures source conditioning under fixed evidence and explicit matched controls\\

\bottomrule
\end{tabular}
\end{table*}

\section{Related Work}
\label{sec:related}

\paragraph{Relation and source information.}
Evidence-based claim verification has been widely studied through benchmarks
such as FEVER and HoVer \cite{thorne2018fever,jiang2020hover}.
Claim--evidence relation has long been modeled through stance, entailment,
and evidence reasoning
\cite{baly2018stance,si2021topic,krishna2022proofver}. Evidence retrieval is also central to verification, with recent work studying
both retrieval quality and realistic open-domain evidence
\cite{zheng2024evidence,chen2024complex,venktesh2025factir,
nanhekhan2025flashcheck}. Source information has also been explored in several forms:
unreliable-domain lists \cite{karadzhov2017external}, joint models of stance
and source reliability \cite{popat2017truth}, learned source
representations \cite{popat2018declare}, and publisher-level trust
estimation \cite{pratelli2025tropic}. Recent approaches integrate reliability into retrieval-augmented generation
\cite{hwang2025rarag} or source-aware graphs \cite{gu2026hetermv}. 

\paragraph{Leakage and source-aware intervention.}
Other work focuses on how source information should change the verification
pipeline. Recent LLM-based fact-checking systems also modify evidence
acquisition or reasoning, including adaptive retrieval under knowledge
conflicts, dependency-aware claim verification, and knowledge-graph-based
contrastive reasoning \cite{zhang2026knowfc,wu2026dagfc,lourenco-etal-2026-kg}.
CREDULE/EVVER-Net detects credible, unreliable, and leaked evidence and
removes risky items \cite{chrysidis2024credule}, while work on missing
counter-evidence shows that retrieved fact-check pages can make evaluation
unrealistic \cite{glockner2022missing}. CONFACT studies source
filtering, credibility-aware ranking, and source context under conflicting
retrieval \cite{ijcai2025p1073}. RA-RAG incorporates estimated reliability
into retrieval and aggregation \cite{hwang2025rarag}, and ClaimCLAIRE uses
reliability inside an agentic retrieval and synthesis process
\cite{liu2026claimclaire}. ProvenanceGuard instead treats source attribution
as an additional factuality signal in agent traces
\cite{alvarez2026provenanceguard}. 

\paragraph{Positioning of PA-FC}
Unlike evidence-changing approaches, PA-FC modifies only the verifier's
description of a fixed evidence set. The closest earlier ideas are the joint
stance--reliability modeling by Popat et al.~\cite{popat2017truth} and the
source-aware verifier of DeClarE~\cite{popat2018declare}; CREDULE is closest
in its treatment of leakage \cite{chrysidis2024credule}, while CONFACT is
closest among recent LLM-based systems in explicitly studying source-aware
generation \cite{ijcai2025p1073}. Our contribution is to measure these signals' verifier-side value under
the \emph{same evidence} and identify when conditioning is useful
(Table~\ref{tab:rw}).

\section{Methodology}
\label{sec:method}

\begin{figure*}[t]
\centering
\includegraphics[width=.98\textwidth]{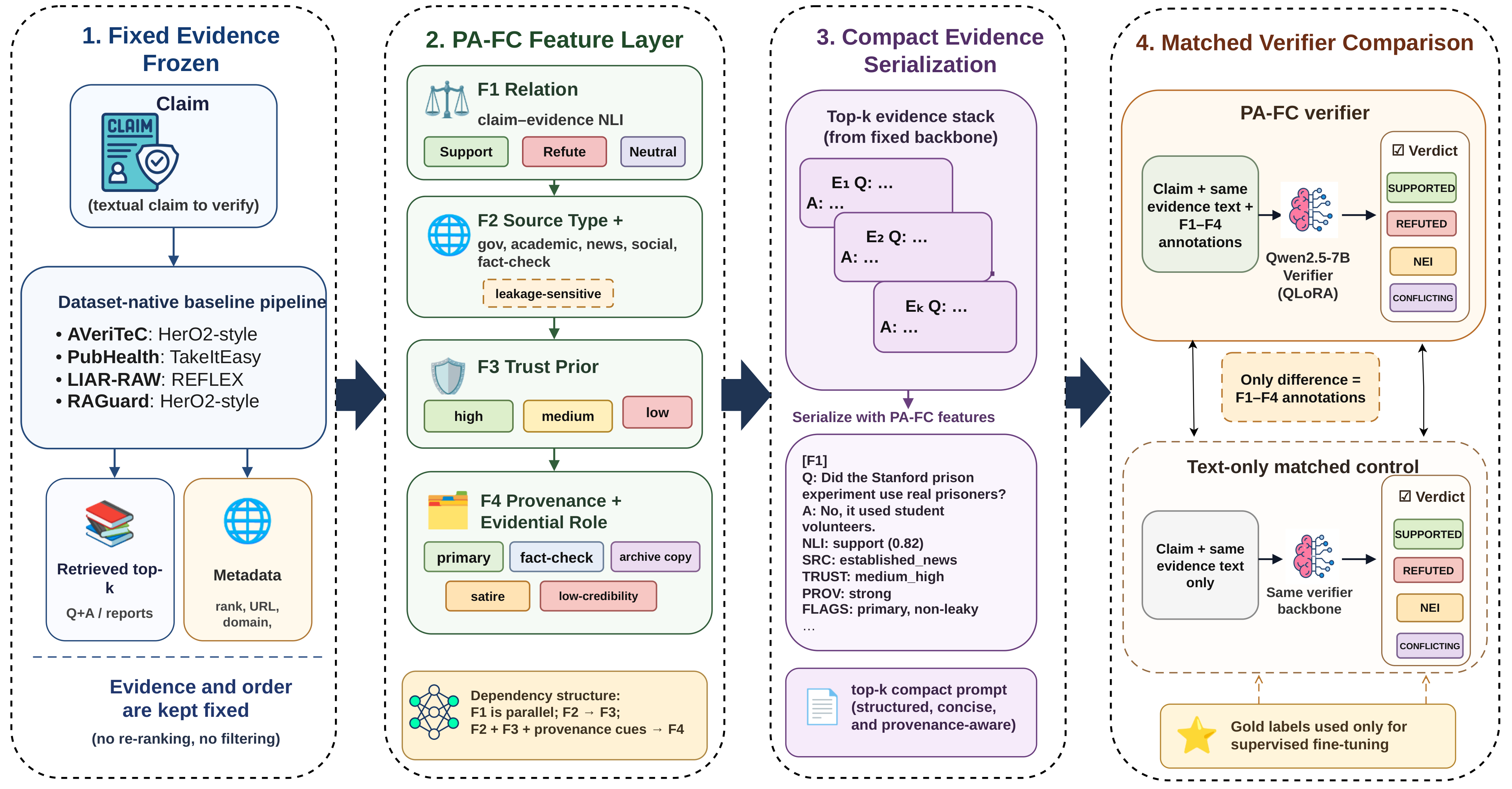}
\caption{PA-FC fixed-evidence architecture. The evidence backbone is frozen; F1--F4 annotate each item; compacted evidence is supplied to the same verifier family used by the evidence-only control. Gold labels are used only as supervised targets.}
\Description{Pipeline diagram of PA-FC. The retrieved evidence is frozen; each item is annotated with F1 to F4 descriptions, compacted into one line, and passed to the same verifier family used by the evidence-only control.}
\label{fig:arch}
\end{figure*}

In this section, we present \textit{Provenance-Aware Fact Checking}
(\pafc{}), our post-retrieval evidence-conditioning framework. \pafc{}
operates on the evidence returned by retrieval and changes only how that evidence is presented to the verifier. It keeps the evidence items and their order unchanged, while augmenting each item with four interpretable descriptions: claim--evidence relation (F1), source family and leakage sensitivity (F2), source-level trust prior (F3), and item-level provenance and evidential role (F4). As summarized in Table~\ref{tab:roles}, F1 is computed from the claim and evidence, while F2-F4 follow a hierarchy: F2 identifies the source and page family, F3 derives a source-level prior from F2, and F4 combines F2/F3 with page-specific cues. Figure~\ref{fig:arch} summarizes the complete fixed-evidence PA-FC pipeline and its matched evidence-only comparison.

\begin{table}[t]
\caption{Roles of the four \pafc{} description groups. F3 is derived
from F2, while F4 combines F2/F3 with item-specific cues.}
\label{tab:roles}
\centering
\scriptsize
\begin{tabular}{p{.55cm}p{2.2cm}p{4.2cm}}
\toprule
 & Question answered & Why insufficient alone \\
\midrule
F1 & What does the item say about the claim?
   & Relation alone does not establish source authority,
     originality, or leakage safety. \\
F2 & What type of source/page produced it?
   & Source family is coarse; unresolved does not imply unreliable. \\
F3 & What source-level prior applies?
   & Source reputation does not determine the factuality or role
     of a particular page. \\
F4 & What evidential role and visible risks does the item have?
   & Item-level summary; it does not recover hidden provenance
     lineage or temporal validity. \\
\bottomrule
\end{tabular}
\end{table}

\subsection{Problem Setup and PA-FC Conditioning}
\label{sec:problem}

Let $c$ denote a claim to be verified and $E_c=(e_1,e_2,\ldots,e_k)$
the ordered evidence returned by the dataset-specific retrieval
pipeline, where $e_i$ is the textual representation of the $i$th
evidence item. For each item, $u_i$ denotes its \emph{full source URL}, for example \texttt{https://example-news.com/\allowbreak fact-check/\allowbreak claim-123}, and $d_i$ denotes the registered domain extracted from it, \texttt{example-news.com}. We distinguish the two because they carry
different information: $d_i$ identifies the source host, whereas the
full URL $u_i$ can additionally reveal page-level information through
its path, such as a fact-check section or an archive wrapper. In our
source-control experiments, \emph{raw URL} refers to $u_i$, while
\emph{raw domain} refers only to $d_i$. We use $m_i$ for optional
source-medium information associated with the item, such as a social
post, forum page, document, image, video, or generic web page.

Without \pafc{}, the verifier jointly reads the claim and all retrieved
evidence and predicts one final claim-level label:
\begin{equation}
\hat y_{\mathrm{base}}
=
\arg\max_{y\in\mathcal{Y}}
p_{\theta_{\mathrm{base}}}(y\mid c,E_c),
\label{eq:base}
\end{equation}
where $\mathcal{Y}$ is the label set of the corresponding dataset.

For each evidence item, \pafc{} constructs a compact description
\begin{equation}
z_i=g(c,e_i,u_i,m_i),
\label{eq:zi}
\end{equation}
where $g$ uses a frozen pretrained Natural Language Inference
(NLI) model~\cite{he2023debertav3} for F1 and fixed
source/provenance rules for F2--F4. The output $z_i$ is structured text,
not a neural embedding:
\begin{equation}
z_i =
\bigl(
\underbrace{r_i,\kappa_i}_{\mathrm{F1}},
\underbrace{b_i,\lambda_i}_{\mathrm{F2}},
\underbrace{T_i}_{\mathrm{F3}},
\underbrace{P_i,\mathcal{F}_i}_{\mathrm{F4}}
\bigr).
\end{equation}
where $r_i$ and $\kappa_i$ are the F1 relation and its confidence;
$b_i$ and $\lambda_i$ are the F2 source family and leakage flag;
$T_i$ is the visible F3 trust level; $P_i$ is the visible F4
provenance/evidential-role level; and $\mathcal{F}_i$ contains the
active F4 role and risk flags. Intermediate quantities used to
construct these visible fields are introduced in the corresponding
subsections.

The conditioned verifier receives the same evidence with $z_i$
attached to each item:
\begin{equation}
\hat y_{\mathrm{PAFC}}
=
\arg\max_{y\in\mathcal{Y}}
p_{\theta_{\mathrm{PAFC}}}
\left(
y\mid c,\{(e_i,z_i)\}_{i=1}^{k}
\right).
\label{eq:pafc}
\end{equation}

To isolate the effect of the added description, we compare the
evidence-only and \pafc{} conditions under the same experimental
setup: the same dataset split, evidence items and order, retained
evidence count ($k=10$ in the main configuration), verifier family,
training budget, context limit, decoding rule, and evaluator. The
systematic difference is whether each evidence item is accompanied
by $z_i$. We refer to this as a \emph{matched comparison}. 

\subsection{F1: Claim--Evidence Relation}
\label{sec:f1}

F1 captures the semantic relation between the claim and each retrieved
evidence item. For every pair $(e_i,c)$, we use a pretrained
DeBERTa-v3-large NLI cross-encoder~\cite{he2023debertav3}, with the
evidence as the \emph{premise} and the claim as the \emph{hypothesis}.
The model estimates whether the evidence entails, contradicts, or is
neutral with respect to the claim; we expose these outcomes as
\emph{support}, \emph{refute}, and \emph{neutral}, respectively.

Let $\mathbf{p}_i=[p_i^{\mathrm{sup}},p_i^{\mathrm{ref}},p_i^{\mathrm{neu}}]$
be the three NLI probabilities. We retain the highest-scoring relation
and its confidence:
\begin{equation}
r_i =
\arg\max_{r\in
\{\mathrm{sup},\mathrm{ref},\mathrm{neu}\}}
p_i^r,
\qquad
\kappa_i=\max_r p_i^r .
\label{eq:f1}
\end{equation}
For example, probabilities $[0.03,0.94,0.03]$ are compacted as
\texttt{NLI: refute (0.94)}. 

F1 is claim-specific: the same passage can have different relations
to different claims. However, semantic relation alone is insufficient
for deciding evidential quality. A satire page, for example, may
explicitly state a false claim and therefore receive a high
\emph{support} score. F1 tells the verifier \emph{what the evidence
says about the claim}; it does not indicate \emph{what type of source
produced the evidence}. F2 provides this source-level description.

\subsection{F2: Source Family and Leakage Sensitivity}
\label{sec:f2}

F2 identifies where an evidence item comes from. It starts from the
full URL $u_i$, rather than only the domain. We canonicalize each URL and recover the original URL from archive links when possible, attributing the item to its original publisher. For example, an archived reuters page is associated with Reuters rather than
\texttt{web.archive.org}. The registered domain $d_i$ is then
extracted while accounting for multi-part suffixes; for example,
\texttt{www.bbc.co.uk/news/...} is resolved to
\texttt{bbc.co.uk}.

The source family is determined through an ordered source-resolution
inventory, evaluated from the most specific rule to the least specific:
\begin{equation}
\begin{aligned}
\text{path rule} &> \text{registered-domain rule} \\
&> \text{suffix rule} \\
&> \text{source-medium fallback} > \text{unknown}.
\end{aligned}
\label{eq:f2-order}
\end{equation}

Path-level matching allows different page types on the same host to
be distinguished. For example,
\path{reuters.com/fact-check/...} can be identified as a
fact-check page, whereas
\path{reuters.com/world/...} remains established news. If no path
rule matches, F2 checks the registered domain. If the domain is not
directly resolved, a broader suffix rule can identify categories such
as government or academic sources. When URL-based rules are
insufficient, the source-medium information $m_i$ provides a fallback
for recognizable social, forum, or blog content. If none of these rules applies, the evidence item is assigned to the \textit{unknown} source family. This indicates that the source could not be resolved by the inventory, rather than that it is unreliable.

The evaluated inventory contains 1,097 configured rule entries
covering 1,079 distinct patterns: approximately 1,029 registered-domain
rules, 34 suffix rules, and 25 path rules, together with a small number
of provider and fallback entries (see \href{https://github.com/gauravkumar62024/PA-FC-Provenance-Aware-Fact-Checking/blob/main/Technical%20Appendix.pdf}{Supplementary Sec.~S1}).  

For evidence item $i$, F2 outputs
\begin{equation}
\mathrm{F2}_i=(b_i,q_i,\lambda_i),
\label{eq:f2}
\end{equation}
where $b_i$ is the assigned source family, $q_i$ is the confidence of
the source-resolution match, and $\lambda_i\in\{0,1\}$ is the
leakage-sensitivity flag.

Importantly, $q_i$ measures confidence in the \emph{source
classification}, not confidence that the page is factually correct.
A precise curated match can receive high confidence, whereas broader
matches receive lower confidence. Similarly, $\lambda_i$ is not a
falsity label; it indicates that a page may expose an already
adjudicated benchmark verdict. A professional fact-check page can
therefore be both a reliable source and leakage-sensitive for
evaluation.

\subsection{F3: Source-Level Trust Prior}
\label{sec:f3}

Prior source-aware fact-verification work has shown that source credibility
and reliability can help interpret evidence
\cite{popat2017truth,popat2018declare,pratelli2025tropic,hwang2025rarag}.
\pafc{} follows this motivation, but uses an explicit and auditable ordinal
construction rather than calibrated probabilities of truth.

F2 assigns each evidence item to a source family $b_i$; F3 converts this
categorical description into an ordered source-level prior. Each family is
assigned a fixed base value $\pi_{b_i}$: government and official sources
$0.95$, academic and scientific sources $0.90$, fact-checkers $0.88$,
established news $0.76$, aggregators $0.55$, unknown sources $0.50$, blogs
and self-published sources $0.48$, forums and community sites $0.40$, social
platforms $0.38$, low-credibility sources $0.20$, and cyber-abuse or fraud
signals $0.10$. These values are fixed construction heuristics, not parameters learned from
benchmark labels or calibrated truth probabilities; they encode only a
relative ordering among broad source families.

Because F2 source matches can differ in specificity, F3 slightly adjusts the
base prior using the match confidence $q_i$:
\begin{equation}
t_i=
\operatorname{clip}_{[0,1]}
\left(
\pi_{b_i}+\delta(q_i)
\right),
\label{eq:f3}
\end{equation}
where $\operatorname{clip}_{[0,1]}(x)=\min(1,\max(0,x))$ keeps the value
within $[0,1]$, and
\begin{equation}
\delta(q_i)=
\begin{cases}
+0.02, & \text{high-confidence match},\\
0, & \text{medium or audit-derived match},\\
-0.03, & \text{low-confidence match}.
\end{cases}
\label{eq:f3-delta}
\end{equation}

The adjustment is deliberately small so that source-match specificity can refine, but not substantially change, the prior associated with a source family. The offsets are fixed construction heuristics rather than learned
or calibrated parameters; their purpose is to reflect match specificity while preserving the underlying source-family ordering.

The numeric score $t_i$ is used internally. The verifier instead receives a
coarse trust level $T_i$:
\begin{equation}
T_i=
\begin{cases}
\text{high}, & t_i\ge0.85,\\
\text{medium-high}, & 0.65\le t_i<0.85,\\
\text{medium}, & 0.45\le t_i<0.65,\\
\text{low}, & 0.25\le t_i<0.45,\\
\text{very-low}, & t_i<0.25.
\end{cases} 
\label{eq:f3-bins}
\end{equation}

These thresholds are fixed serialization boundaries rather than calibrated probability cutoffs.  The resulting labels are therefore relative source-level descriptions within \pafc{}, not standardized
credibility classes; the complete priors and rationale are given in Supplementary Secs.~S1--S2.

\subsection{F4: Item-Level Provenance and Evidential Role}
\label{sec:f4}

Two pages from the same source family can play very different evidential
roles. For example, the same news domain may host an original interview,
a reproduced official document, a copied wire report, or a fact-check
article. F4 therefore operates at the individual-item level. It reuses the
information already provided by F2 and F3, including the source family,
leakage flag, and source-level trust prior and augments it with page-specific
signals such as archive or copy status, the domain and URL path,
source-medium information, and a small set of conservative textual cues.

For each evidence item, F4 constructs a set of active evidential-role and
risk cues, $L_i=\{\ell_1,\ell_2,\ldots\}$.
Representative positive cues include
\emph{primary or authoritative source},
\emph{academic or scientific source},
\emph{intergovernmental or official organization},
\emph{official record},
\emph{established secondary report},
\emph{fact-check article},
\emph{statistical or data reference},
and \emph{official statement}.
Representative cautionary cues include
\emph{low-credibility source},
\emph{satire or humor},
\emph{social-platform post},
\emph{forum or community discussion},
\emph{self-published page},
\emph{aggregator},
\emph{archive or copy},
and \emph{malformed or unresolved source information}.

These cues describe the likely evidential role or risk associated with the
page; they are not direct truth labels. For example, an \emph{archive or copy}
cue does not imply that the content is false. Rather, it indicates that the
page may be derivative instead of an independent original source.

F4 summarizes the active cues by starting from a neutral value of $0.50$ and
adding a fixed weight $w_\ell$ for each detected cue:
\begin{equation}
a_i=
0.50+\sum_{\ell\in L_i} w_\ell.
\label{eq:f4-ai}
\end{equation}
Here, $a_i$ is the intermediate item-level provenance and evidential-role
score before the source-level prior is incorporated. It is a heuristic score,
not a probability. Representative positive weights include $+0.25$ for a primary or
authoritative source, $+0.20$ for an academic or scientific source,
$+0.15$ for an official record, and $+0.10$ for a fact-check article.
Cautionary cues reduce the score, for example $-0.30$ for satire or humor,
$-0.18$ for a social-platform post, $-0.15$ for a forum or community
discussion, and $-0.04$ for an archive or copy. These weights encode
relative evidential roles rather than article-level truth (see Supplementary Secs.~S1--S2).

F4 then combines the item-level score $a_i$ with the F3 source prior $t_i$:
\begin{equation}
s_i^{(4)}
=
\operatorname{clip}_{[0,1]}
\left(
0.75a_i+0.25t_i
\right).
\label{eq:f4-score}
\end{equation}
The $0.75/0.25$ mixture is fixed in the evaluated implementation and is not
a learned loss weight. The larger weight on $a_i$ emphasizes the evidential
role of the current page, while the smaller contribution from $t_i$ retains
the broader source-level context. This allows a page from a generally trusted source to still be represented as copied, secondary, or otherwise cautionary (see Supplementary Sec.~S2).
The resulting score is mapped to a readable item-level provenance and
evidential-role level:
\begin{equation}
P_i=
\begin{cases}
\text{strong}, & s_i^{(4)}\ge0.80,\\
\text{moderate}, & 0.60\le s_i^{(4)}<0.80,\\
\text{weak}, & 0.40\le s_i^{(4)}<0.60,\\
\text{very-weak}, & s_i^{(4)}<0.40.
\end{cases}
\label{eq:f4-bins}
\end{equation}
These thresholds are fixed serialization bins, not learned or calibrated evidential-strength classes; \emph{strong}, \emph{moderate}, \emph{weak}, and \emph{very-weak} denote relative item-level strength within \pafc{}. F4 remains an evidential-role summary rather than complete provenance
reconstruction.
\subsection{Compact Serialization and Conditioned Fine-Tuning}
\label{sec:serialize}

The internal numbers above are not shown to the verifier. Each item keeps its
original text and gains one short line, the textual form of $z_i$:
\begin{quote}\footnotesize\ttfamily
[E1] Q: \ldots\ A: \ldots\\
NLI: refute (0.94) | SRC: fact\_checker |\\
TRUST: high | PROV: weak |\\
FLAGS: fact\_check, satire, leakage\_sensitive
\end{quote}

The compactor drops raw probabilities, F3/F4 scores, redundant identifiers,
inactive flags, and long cue lists, retaining only interpretable fields. The
matched evidence-only control uses the same claim and the same evidence blocks
with this one line removed, so the two conditions are byte-identical apart
from $z_i$.

These records are converted into the verifier's instruction-tuning format for
supervised fine-tuning; the instruction lists the dataset's allowed labels and
tells the model to treat the evidence as the factual basis and the added line as
conditioning. \emph{Gold verdicts enter only at this stage as supervised
targets; they are never used to compute any F1--F4 value.} At inference, the
model reads the claim and the same ordered evidence stack, each item carrying
its $z_i$, and emits one label. F1--F4 do not vote and no hand-written rule maps
their values to a verdict; the verifier learns during fine-tuning how to use the
description. Throughout, the retrieved evidence remains unchanged.
\section{Experimental Setup}
\label{sec:experimental}

\subsection{Datasets}
\label{sec:datasets}

We evaluate \pafc{} on four fact-verification settings with different
domains, label spaces, and evidence characteristics; their statistics and
evaluation subsets are summarized in Table~\ref{tab:data}.
AVeriTeC~\cite{schlichtkrull2023averitec} is evaluated on its
500-claim development split because official test gold labels are not
distributed for direct local label-level evaluation; this follows prior
AVeriTeC system work
\cite{malon2024papelo,ullrich2024aic,ftouhi2025oldjoe}.
We report label-level metrics rather than the shared-task evidence-gated
score because retrieval and question quality are intentionally held fixed.
PubHealth~\cite{kotonya2020pubhealth} uses its standard four-label split,
and we evaluate all 1,231 test claims. RAGuard~\cite{zeng2025raguard}
uses the original released split for misleading-retrieval evaluation.
LIAR-RAW~\cite{yang2022liarraw,wang2017liar} is evaluated on all
1,251 test claims using the three-class mapping adopted by
REFLEX~\cite{kong2026reflex}.

\begin{table*}[t]
\caption{Datasets and evaluation subsets. LIAR-RAW uses the three-class
REFLEX mapping for the main results.}
\label{tab:data}
\centering
\small
\begin{tabular}{l l c l l c}
\toprule
Dataset & Domain & Labels & Train/Dev/Test &
Evidence representation & Eval. $n$\\
\midrule
AVeriTeC
& Open-domain Web
& 4
& 3,068/500/1,000
& Q--A evidence + source URLs
& 500 \\

PubHealth~\cite{kotonya2020pubhealth}
& Public health
& 4
& 9,804/1,227/1,231
& Review/explanation + cited URLs
& 1,231 \\

RAGuard
& Misleading retrieval
& 2
& 2,648 claims; released split
& 16,331 supporting/misleading/unrelated docs
& 266\\

LIAR-RAW
& Political statements
& 3 (6 native)
& 10,065/1,274/1,251
& $\approx$12.3 raw reports/claim
& 1,251 \\
\bottomrule
\end{tabular}
\end{table*}

\subsection{Baselines and Implementation Details}
\label{sec:baselines_impl}

We use reference systems associated with each evaluation setting.
For AVeriTeC~\cite{schlichtkrull2023averitec}, HerO2~\cite{yoon2025hero2} provides the main reference pipeline, and we report both its published result and our reproduction. For PubHealth~\cite{kotonya2020pubhealth}, TakeItEasy~\cite{yang2024takeiteasy}
serves as the reference system; its reproduced version and \pafc{} use the
same test split, label mapping, and evaluator. RAGuard\cite{zeng2025raguard} evaluates robustness
under misleading retrieval; because reusable baseline training code is not
available, we use its released split and construct the reference condition
with the HerO2 pipeline on the same evidence used by \pafc{}. For
LIAR-RAW, REFLEX~\cite{kong2026reflex} provides the published reference
and the three-class label mapping. Its published result is contextual
because REFLEX uses activation steering and evaluates only evidence-bearing
claims, whereas our evaluation includes all 1,251 test samples.

\textbf{Baseline taxonomy.}
\textbf{(P) Published} results provide context across potentially differing
protocols; \textbf{(R) Reproduction} reruns reference pipelines; and
\textbf{(M) Matched} controls share the verifier, prompt, training, seeds,
and evaluator with \pafc{} but omit its metadata line. KnowFC~\cite{zhang2026knowfc} and
KG-CRAFT~\cite{lourenco-etal-2026-kg} are discussed in Sec.~2 but
excluded from matched baselines because they alter the evidence pipeline
or evaluation protocol.

\textbf{Implementation.}

We evaluate Qwen2.5-7B-Instruct~\cite{qwen2024} and
Llama-3.1-8B-Instruct~\cite{grattafiori2024llama}, trained in
LLaMA-Factory~\cite{zheng2024llamafactory} with 4-bit
QLoRA~\cite{dettmers2023qlora}, rank 16 ($\alpha=32$), dropout
0.05, three epochs, and a 4,096-token context limit. 
For paired significance analysis, we use 10,000 non-parametric bootstrap
resamples (seed 2026), McNemar's test with continuity correction
~\cite{mcnemar1947}, and Bowker's symmetry test~\cite{bowker1948}.
Bowker tests prediction redistribution, not improvement. Hash-based rules
cost $0.11\,\mu$s/item, URL canonicalization about $4\,\mu$s/item,
and F1 NLI 16.4\,ms/item (batch size 16); conditioning adds 12--25\% tokens.
Table~\ref{tab:cost} summarizes costs, with configurations and statistics
in Supplementary Sec.~S3.
Code, configurations, and the source-resolution inventory are
publicly available. \footnote{Code:
\url{https://github.com/gauravkumar62024/PA-FC-Provenance-Aware-Fact-Checking}}

\begin{table}[t]
\caption{Training budget and conditioning overhead. F2--F4 processing is
computationally negligible relative to training; F1 NLI and additional
prompt tokens account for the main conditioning costs.}
\label{tab:cost}

\centering
\small
\setlength{\tabcolsep}{2pt}

\begin{tabular*}{\columnwidth}
{@{\extracolsep{\fill}}lrrrr@{}}
\toprule
& AVeriTeC & RAGuard & PubHealth & LIAR-RAW\\
\midrule
Train examples
& 3,068 & 2,118 & 9,804 & 10,065\\
Training wall-clock
& $\approx 9$ h & $\approx 2.5$ h & $\approx 16$ h & $\approx 14$ h\\
Peak GPU memory
& $\approx 24$ GB & $\approx 18.5$ GB & $\approx 22$ GB & $\approx 22$ GB\\
Inference
& $\approx 5$ min & $\approx 2$ min & $\approx 14$ min & $\approx 12$ min\\
F1 preprocessing
& $\approx 15$ min & $\approx 6$ min & $\approx 30$ min & $\approx 30$ min\\
Canonicalise + rules
& $\approx 0.2$ s & $\approx 0.1$ s & $\approx 0.4$ s & $\approx 0.4$ s\\
\bottomrule
\end{tabular*}
\end{table}

\subsection{Reproducibility Checks and Evaluation Discipline}
\label{sec:reproducibility}

We distinguish the repeatability of conditioned performance from the
uncertainty of the \pafc{} effect. All primary \pafc{} results are averaged over
three seeds, $\{42,191,999\}$, with the ranges of Macro-F1 and accuracy standard deviations reported in Table~\ref{tab:main}. The largest observed
Macro-F1 standard deviation is $0.0153$ (LIAR-RAW/Llama-3.1), indicating
that the conditioned results are stable across seeds. Small differences in
single-seed ablations or source-representation ladders are therefore
interpreted cautiously unless supported by paired claim-level evidence.  We also control two potential sources of accidental advantage. First, all prompt variants are generated by the same serializer; removing the metadata line leaves the claim, evidence text, ordering, and target unchanged. Second, all examples fit the 4,096-token limit (maximum 4,034), and the evidence budget is fixed at $k=10$. \\
For AVeriTeC, we report Macro-F1 and accuracy on the 500-claim
development split, as test labels are unavailable for local
evaluation~\cite{malon2024papelo,ullrich2024aic,ftouhi2025oldjoe}.
These are not official leaderboard scores, which also assess
evidence quality, held fixed in our evaluation.

\section{Results and Discussion}
We first evaluate whether \pafc{} improves fact verification across datasets
and verifier families, and then examine which information and evidence
conditions drive the observed behavior. 
\subsection{Overall Performance and Paired Validation}
\label{sec:main-results}

\begin{table}[t]
\caption{Primary cross-dataset results. (P) denotes published context and
(R) a reproduced reference pipeline. PA-FC rows report three-seed means
over $\{42,191,999\}$; across the PA-FC dataset--model pairs, standard
deviations range from $0.001$ to $0.015$ for \mf{} and from $0.002$ to
$0.012$ for accuracy.}
\label{tab:main}

\centering
\small
\setlength{\tabcolsep}{2.5pt}

\begin{tabular*}{\columnwidth}
{@{\extracolsep{\fill}}llcc@{}}
\toprule
Dataset & System & \mf{} & Acc.\\
\midrule

\multirow{4}{*}{AVeriTeC}
& (P) HerO2 \cite{yoon2025hero2} & 0.38 & 0.68\\
& (R) HerO2  & 0.37 & 0.68\\
& PA-FC + Qwen2.5 & \textbf{0.45} & \textbf{0.70}\\
& PA-FC + Llama-3.1 & 0.44 & 0.69\\

\midrule

\multirow{4}{*}{PubHealth}
& (P) TakeItEasy \cite{yang2024takeiteasy} & 0.71 & 0.83\\
& (R) TakeItEasy  & 0.75 & 0.84\\
& PA-FC + Qwen2.5 & \textbf{0.79} & \textbf{0.86}\\
& PA-FC + Llama-3.1 & 0.76 & 0.85\\

\midrule

\multirow{4}{*}{RAGuard}
& (P) RAGuard (Misleading) \cite{zeng2025raguard} & -- & 0.46\\
& (R) HerO2 & 0.46 & 0.55\\
& PA-FC + Qwen2.5 & 0.66 & 0.66\\
& PA-FC + Llama-3.1 & \textbf{0.67} & \textbf{0.67}\\

\midrule

\multirow{4}{*}{LIAR-RAW}
& (P) REFLEX, 855-item subset \cite{kong2026reflex} & 0.51 & --\\
& (R) REFLEX, 1,251 items & 0.37 & 0.45\\
& PA-FC + Qwen2.5 & \textbf{0.47} & \textbf{0.51}\\
& PA-FC + Llama-3.1 & 0.46 & 0.47\\

\bottomrule
\end{tabular*}
\end{table}

PA-FC improves over the reference pipelines across four datasets
(Table~\ref{tab:main}), but matched comparisons
(Table~\ref{tab:stats}) are needed to isolate the conditioning effect.
Table~\ref{tab:main} reports three-seed means with standard-deviation
ranges of 0.001--0.015 for Macro-F1 and 0.002--0.012 for accuracy; paired significance tests require claim-level predictions, which are
unavailable for the published (P) rows, so significance is assessed on the
paired comparisons in Table~\ref{tab:stats}.
 PubHealth shows a
significant +0.04 \mf{} gain (95\% CI [+0.02,+0.06]), and LIAR-RAW
shows the largest reliable matched gain of +0.11 ([+0.07,+0.14]).
AVeriTeC's +0.046 interval includes zero (five net corrections).
On RAGuard, the apparent +0.21 gain over the reproduced pipeline becomes
-0.010 against the matched control, showing why baseline choice matters.

\begin{table}[t]
\caption{Paired prediction-level validation. (M) denotes the strictly
matched evidence-only comparison and (R) the reproduced reference
pipeline. Differences and intervals are recomputed from the canonical
paired prediction files, rather than by subtracting the rounded means in
Table~\ref{tab:main}. Bold values indicate statistically supported matched
gains.}
\label{tab:stats}
\centering
\small
\setlength{\tabcolsep}{2pt}

\resizebox{\columnwidth}{!}{%
\begin{tabular}{@{}llrrrrrr@{}}
\toprule
Dataset & vs. & $n$ & $\Delta$\mf{} & 95\% CI &
Net & McN. $p$ & Bowker $p$\\
\midrule

AVeriTeC & R
& 500 & +0.07 & [+0.00,+0.14]
& +10 & 0.35 & $4.01\!\times\!10^{-8}$\\

AVeriTeC & M
& 500 & +0.046 & [-0.017,+0.107]
& +5 & 0.603 & 0.30\\

PubHealth & M
& 1,231 & \textbf{+0.04} & \textbf{[+0.02,+0.06]}
& +49 & \textbf{$<0.001$} & 0.12\\

RAGuard & R
& 266 & +0.21 & [+0.13,+0.29]
& +33 & 0.002 & $1.49\!\times\!10^{-16}$\\

RAGuard & M
& 266 & -0.010 & [-0.06,+0.04]
& -1 & 1.00 & 0.17\\

LIAR-RAW & M
& 1,251 & \textbf{+0.11} & \textbf{[+0.07,+0.14]}
& +73 & \textbf{$<0.001$} & $4.39\!\times\!10^{-33}$\\

\bottomrule
\end{tabular}%
}
\end{table}

The paired tests reinforce the same mixed pattern.  Bowker's test is reported
only as a diagnostic of directional class-to-class redistribution: for
example, the AVeriTeC reproduction comparison has a highly asymmetric
transition matrix despite a non-significant McNemar test. We therefore do
not interpret Bowker significance itself as evidence of better predictions.

The reliable gains are concentrated in labels that require judging
\emph{evidential sufficiency}, rather than being distributed uniformly
across classes. On PubHealth, the \textit{Mixture} and \textit{Unproven} label categories improve by +0.157 and +0.153 F1, respectively; on LIAR-RAW, \textsc{True} and \textsc{Half-True} labels improve by +0.148 and +0.135.
The AVeriTeC diagnostic comparison against the reproduced pipeline likewise shows positive changes for \textsc{NEE}
(+0.114) and \textsc{Conflicting} (+0.124), although their individual
intervals include zero. Overall, PA-FC is most useful in decision regions
where the verifier must distinguish complete support from insufficient,
mixed, or partially supportive evidence; Sec.~\ref{sec:bounds} shows that
this pattern is itself conditional on the evidence regime.

\subsection{Which Information Groups Matter?}
\label{sec:ablation}

\begin{table}[t]
\caption{Verifier-visible information-group ablation. F3 is derived from
F2, while F4 combines F2/F3 with item-specific cues; rows therefore measure
exposed information configurations rather than independent causal effects.
Each dataset column belongs to one internally consistent ablation family and
should be read relative to its own ``No features'' anchor.}
\label{tab:abl}

\centering
\small
\setlength{\tabcolsep}{0.9pt}

\begin{tabular*}{\columnwidth}
{@{\extracolsep{\fill}}l*{8}{c}@{}}
\toprule
& \multicolumn{2}{c}{AVeriTeC}
& \multicolumn{2}{c}{RAGuard}
& \multicolumn{2}{c}{PubHealth}
& \multicolumn{2}{c}{LIAR-RAW}\\
Condition
& M-F1 & Acc.
& M-F1 & Acc.
& M-F1 & Acc.
& M-F1 & Acc.\\
\midrule

No features
& 0.38 & 0.68 & 0.46 & 0.55 & 0.75 & 0.84 & 0.37 & 0.44\\
F1
& 0.41 & 0.70 & 0.65 & 0.65 & 0.74 & 0.84 & 0.38 & 0.46\\
F2
& 0.44 & 0.69 & 0.63 & 0.64 & 0.57 & 0.72 & 0.37 & 0.44\\
F3
& 0.44 & 0.70 & 0.66 & 0.66 & 0.75 & 0.86 & 0.38 & 0.46\\
F4
& 0.44 & 0.71 & 0.64 & 0.64 & 0.75 & 0.84 & 0.39 & 0.47\\
F2+F3
& 0.43 & 0.69 & 0.62 & 0.63 & 0.74 & 0.84 & 0.38 & 0.46\\
F1+F2
& 0.41 & 0.69 & 0.65 & 0.65 & 0.74 & 0.83 & 0.37 & 0.46\\
F1+F4
& 0.41 & 0.70 & \textbf{0.68} & \textbf{0.68}
& 0.76 & 0.86 & 0.38 & 0.47\\
F1+F2+F3
& 0.40 & 0.68 & 0.66 & 0.66 & 0.66 & 0.73 & 0.39 & 0.47\\
F1+F3+F4
& 0.41 & 0.66 & 0.63 & 0.65 & 0.76 & 0.86 & 0.39 & 0.48\\
F2+F3+F4
& 0.45 & 0.71 & 0.60 & 0.63 & 0.62 & 0.74 & 0.39 & 0.48\\
All F1--F4
& \textbf{0.46} & \textbf{0.71}
& 0.67 & 0.67
& \textbf{0.79} & \textbf{0.86}
& \textbf{0.46} & \textbf{0.51}\\

\bottomrule
\end{tabular*}
\end{table}

Table~\ref{tab:abl} shows that the information groups interact rather than
contribute additively. The complete F1--F4 configuration is strongest on
AVeriTeC, PubHealth, and LIAR-RAW, while RAGuard is marginally higher with
F1+F4. Several partial combinations degrade substantially, with LIAR-RAW
showing the clearest complementarity: partial configurations remain near
the ablation anchor while the complete description improves markedly.
Thus, the value of source, trust, and item-role information depends on how
these cues are composed with the claim--evidence relation.

\subsection{Relation-Controlled Source Ladder}
\label{sec:ladder}

The information-group ablation does not by itself determine whether the
source/provenance description adds value beyond F1, because the full
condition contains an explicit NLI relation signal. We therefore hold F1
fixed and vary only the additional source representation. 

\begin{table}[!ht]
\caption{Relation-controlled source ladder across the four datasets. Every
row exposes the same F1 relation signal; only the additional source
representation changes. Rows belong to this ladder family and are interpreted
as within-family orderings.}
\label{tab:ladder}

\centering
\small
\setlength{\tabcolsep}{0.9pt}

\begin{tabular*}{\columnwidth}
{@{\extracolsep{\fill}}l*{8}{c}@{}}
\toprule
& \multicolumn{2}{c}{AVeriTeC}
& \multicolumn{2}{c}{RAGuard}
& \multicolumn{2}{c}{PubHealth}
& \multicolumn{2}{c}{LIAR-RAW}\\
Condition
& M-F1 & Acc.
& M-F1 & Acc.
& M-F1 & Acc.
& M-F1 & Acc.\\
\midrule

F1 only
& 0.41 & 0.70 & 0.64 & 0.63 & 0.74 & 0.84 & 0.38 & 0.46\\
F1 + raw domain
& 0.41 & 0.67 & 0.62 & 0.62 & 0.72 & 0.82 & 0.40 & 0.46\\
F1 + raw URL
& 0.39 & 0.69 & 0.61 & 0.61 & 0.72 & 0.82 & 0.39 & 0.43\\
F1 + TLD
& 0.42 & 0.69 & 0.62 & 0.62 & 0.74 & 0.83 & 0.42 & 0.47\\
F1 + shuffled
& 0.43 & 0.67 & 0.63 & 0.64 & 0.75 & 0.85 & 0.42 & 0.48\\
F1 + full F2--F4
& \textbf{0.46} & \textbf{0.71}
& \textbf{0.66} & \textbf{0.67}
& \textbf{0.79} & \textbf{0.86}
& \textbf{0.46} & \textbf{0.51}\\

\bottomrule
\end{tabular*}
\end{table}

Table~\ref{tab:ladder} yields a consistent numerical ordering across all four datasets: the full structured description is the highest-scoring row in each dataset. Relative to F1 alone, the Macro-F1 increments are +0.05 on AVeriTeC (0.41$\rightarrow$0.46), +0.02 on RAGuard (0.64$\rightarrow$0.66), +0.05 on PubHealth (0.74$\rightarrow$0.79), and +0.08 on LIAR-RAW (0.38$\rightarrow$0.46). The two largest increments occur on PubHealth and LIAR-RAW, which are also the two datasets with statistically supported matched gains in Table~\ref{tab:stats}. This strengthens the
interpretation that their gains are not explained by the explicit F1 relation signal alone.

Raw domain and URL encodings are at or below F1 alone on three datasets; LIAR-RAW gains slightly from raw domain but remains below full F2--F4. TLD is more competitive (0.42 on AVeriTeC and LIAR-RAW), while shuffled metadata obtains Macro-F1 scores of 0.43, 0.63, 0.75, and 0.42 across the four datasets. This suggests that source composition may help even without item-level
alignment. Still, the aligned full representation exceeds shuffled metadata by 0.03--0.04 \mf{}; without paired uncertainty, this is an ordering, not a causal estimate of alignment's value.

\begin{table}[t]
\caption{Boundary-condition diagnostics. AVeriTeC subset analyses retain the same frozen evidence; the deletion-versus-conditioning row is a separate
retraining experiment after removing leakage-flagged evidence.}
\label{tab:bounds}

\centering
\fontsize{9.5pt}{11pt}\selectfont
\setlength{\tabcolsep}{1.5pt}

\resizebox{\columnwidth}{!}{%
\begin{tabular}{@{}lllrrrr@{}}
\toprule
Analysis & Subset/condition & $n$ & Base & PA-FC &
$\Delta$ \mf{} & 95\% CI / test\\
\midrule

Fact-check exposure
& No fact-checker item & 322 & 0.42 & 0.42 & -.003
& [-.078,+.072]\\
& $\geq1$ fact-checker item & 178 & 0.39 & 0.52 & +.132
& [+.022,+.234]\\

\midrule

Source resolution
& 0--25\% & 17 & 0.37 & 0.33 & -.048
& [-.288,+.303]\\
& 25--50\% & 48 & 0.34 & 0.34 & +.004
& [-.056,+.070]\\
& 50--75\% & 195 & 0.43 & 0.44 & +.005
& [-.101,+.113]\\
& 75--100\% & 240 & 0.39 & 0.48 & +.089
& [+.002,+.174]\\

\midrule

Delete vs. condition
& Filter only / Filter+PA-FC & 500 & 0.45 & 0.39 & -.055
& $p=.003$; CI [-.099,-.014]\\

\bottomrule
\end{tabular}%
}
\end{table}

\begin{table}[t]
\caption{Quantitative error transitions from diagnostic prediction pairs.
(R) and (M) denote reproduced-reference and matched comparisons,
respectively. Diagnostic pairs are used to characterize failure modes,
not as causal estimates when they differ from the matched comparison.}
\label{tab:qerr}

\centering
\scriptsize
\setlength{\tabcolsep}{1.2pt}
\renewcommand{\arraystretch}{1.05}

\begin{tabular*}{\columnwidth}
{@{\extracolsep{\fill}}lrrrp{4.15cm}@{}}
\toprule
Dataset & Fixed & Broken & Net & Class-level change \\
\midrule

AVeriTeC (R)
& 51 & 41 & +10
& \textsc{Conflicting} rises by $\approx$+0.12 F1 and
  \textsc{NEE} by $\approx$+0.11; majority classes move less. \\

PubHealth (M)
& 115 & 66 & +49
& Largest gains occur on \textsc{Mixture} (+0.16) and
  \textsc{Unproven} (+0.15). \\

RAGuard (R)
& 72 & 39 & +33
& TRUE F1 rises by $\approx$+0.40; the reproduced baseline
  predicts FALSE for 90.6\% of claims. \\

LIAR-RAW (M)
& 237 & 164 & +73
& TRUE/HALF-TRUE recover by $\approx$+0.15/+0.13; FALSE
  predictions fall from 65.9\% to 48.4\%. \\

\bottomrule
\end{tabular*}
\end{table}

\begin{table*}[t]
\caption{Representative qualitative corrections. Abbreviations: NEE=Not Enough Evidence, SUP=Supported, UNP=Unproven, T=True, F=False.}
\label{tab:qual}
\centering\scriptsize
\begin{tabular}{p{1.5cm}p{4.5cm}p{2.0cm}p{7.0cm}}
\toprule
Dataset & Representative claim & Gold/Base/PA-FC & Diagnostic interpretation\\
\midrule
AVeriTeC & Uyghur population grew from 5.55M to 12M over 40 years & NEE/SUP/NEE & near-verbatim repetition is treated as sufficient support even though the evidence does not jointly establish the interval and both endpoints.\\
PubHealth & COVID-era claim attributed to an unnamed physician & UNP/T/UNP & attribution is mistaken for independent verification; the correction separates ``someone said it'' from ``the claim is established.''\\
RAGuard & 1 supporting, 4 misleading, 5 unrelated retrieved documents & T/F/T & misleading retrieval outnumbers support 4:1; the corrected verdict illustrates why relevance alone does not establish evidential authority.\\
LIAR-RAW & records were adjusted, therefore scientists manipulated them to exaggerate warming & F/T/F & a weaker true fact (adjustment) is incorrectly promoted into evidence for a stronger motive/causal accusation.\\
\bottomrule
\end{tabular}
\end{table*}

\subsection{Boundary Conditions}
\label{sec:bounds}

The aggregate results hide substantial variation across evidence regimes. Table~\ref{tab:bounds} summarizes the corresponding subset and control
diagnostics.  Together, these analyses identify conditions under which source conditioning can be
useful without treating any one factor as an independent causal mechanism.
\noindent
\textbf{(i) Fact-check exposure.}
On AVeriTeC, the gain is concentrated in the 178 claims containing a
fact-check page: +0.132 \mf{} (95\% CI [+0.022,+0.234]), while the remaining 322 claims show almost no change (-0.003). \textbf{(ii) Source resolution.} The effect is stronger when more sources are resolved. Only the 75--100\% coverage group shows a positive interval excluding zero (+0.089, CI [+0.002,+0.174]); lower-coverage groups show no clear gain. \textbf{(iii) Source diversity.} RAGuard contains evidence from a single platform, leaving little source variation for F2--F4 to exploit. \textbf{(iv) Conditioning versus deletion.} After removing leakage-flagged evidence, filtering alone reaches 0.45 \mf{}, compared with 0.39 for filtering plus PA-FC ($\Delta=-0.055$, $p=.003$). Thus, whether risky evidence should be kept or removed depends on the quality of the available signal.
Overall, PA-FC is most useful when source information is both available and informative.

\subsection{Error Analysis}
\label{sec:error}

\noindent\textbf{Quantitative analysis.}
Tables~\ref{tab:qerr} and~\ref{tab:stats} show that \pafc{} does not improve all label classes equally. Its corrections concentrate on labels representing incomplete, mixed, or partially supported evidence. The evidence-only verifier tends to favor direct support/refute decisions, even when the retrieved evidence does not fully justify them. \pafc{} reduces this behavior by exposing what an item says about the claim, its source, and evidential role. Consistent with Table~\ref{tab:stats}, the matched gains are +0.04 \mf{} on PubHealth and +0.11 on LIAR-RAW, where \pafc{} reaches 0.79 and 0.47 \mf{}, respectively. Table~\ref{tab:qerr} shows net corrections of +49 and +73 predictions, with the largest class-level improvements on evidence-sensitive labels. AVeriTeC shows a smaller positive change, while the larger RAGuard diagnostic shift mainly reflects the strong single-label bias of its reproduced baseline. Overall, the improvement comes from better separating sufficient evidence from partial, mixed, or uncertain evidence.

\noindent\textbf{Qualitative analysis.}
Table~\ref{tab:qual} illustrates the pattern through representative corrections. The baseline often treats surface agreement as proof: repeated population figures are taken as sufficient without establishing the full claim, an attributed statement is mistaken for independent verification, and adjusted records are used to support a stronger claim about intent. \pafc{} corrects these cases by reading the relation signal alongside source and evidential-role cues, helping the verifier separate \emph{what the evidence says} from \emph{what the evidence actually establishes}. The RAGuard example shows the same difficulty when misleading and unrelated documents surround useful evidence. Remaining errors arise mainly when evidence is ambiguous or source information is unresolved; the model can become too cautious and prefer an insufficiency label.

\subsection{Interpretation}
\label{sec:interpretation}
The results suggest a relation-led but context-shaped effect. F1 (claim--evidence relation) provides the clearest direct signal about how an evidence item relates to the claim,
while F2--F4 provide source and evidential-role context for interpreting that relation.
PA-FC changes only the verifier input, not retrieval, with little F2--F4 computational overhead. Fact-check exposure should also be audited, and filtering versus conditioning should depend on signal quality.

\section{Limitations}
\label{sec:limitations}
PA-FC gains vary: RAGuard shows no matched gain, and AVeriTeC's non-significant improvement concentrates on fact-check exposure and source resolution. PubHealth lacks comparable exposure analysis. Sensitivity to alternative priors, thresholds, or weights remains untested. No gold labels or model predictions are used, but the inventory is partly corpus-informed.
We do not evaluate a fully disjoint registered-domain split, a leave-source-family-out split, or the full system without these forty entries. Our verifiers are two 7--8B instruction-tuned models; smaller and larger verifiers are untested. All four benchmarks are
in English, without additional case studies. Finally, \pafc{} can only interpret retrieved evidence, not recover evidence never retrieved. AVeriTeC uses its public development set because local test labels are unavailable; our Macro-F1 and accuracy are not
official shared-task scores.

\section{Conclusion}
The proposed framework incorporates source and evidential-role information into fact verification under fixed evidence. \pafc{} augments the retrieved evidence with compact descriptions of claim--evidence relation,
source family, source-level trust, and item-level evidential role, without changing retrieval, ranking, or verifier architecture. Our results show that this mainly improves \emph{how evidence is interpreted},
especially when distinguishing complete support from mixed, insufficient, or partially supportive evidence.
Ablation and relation-controlled analyses show that source identity alone is insufficient; structured source and evidential-role information is most
useful alongside the claim evidence relation.
Benefits depend on source resolution, source diversity, and fact-check exposure, requiring matched evidence-only controls. Future work includes unseen and non-English sources, calibrated source priors, adversarial evidence poisoning, and adaptive conditioning versus filtering.

\section*{Ethical Considerations}
Source credibility is socially and politically contested. F2 categories and F3 priors encode editorial assumptions and are not probabilities that a source or article is true. Government, academic, news, community, and fact-check sources can all be right or wrong depending on claim, topic, and time. The primary conditions retain all evidence and expose only coarse ordinal priors, while the filtering experiment is reported as a measured alternative rather than a deployment default. A measured accuracy gain from deleting one high-precision leakage category is not a license to silently remove low-credibility, community, or politically disfavored sources.

The leakage flag should likewise not be read as a negative judgment about professional fact-checkers: such pages are flagged because they can be reliable enough to shortcut the benchmark verdict. Coverage is uneven in the opposite direction. Unresolved sources are more likely to include smaller, regional, or non-English outlets, so a coverage-gated method can distribute benefits unevenly across the Web's long tail. A public rule inventory can also be gamed by adversaries who choose hosting or URL structure to obtain a favorable category. For these reasons, deployment should support rule inspection and versioning, source-assignment audits, periodic updates, and human override. Automated verdicts should remain decision support rather than unreviewable adjudication, and released artifacts should favor URLs, compact excerpts, and derived annotations rather than redistribution of copyrighted articles.

\bibliographystyle{ACM-Reference-Format}
\balance
\bibliography{references}

\end{document}